\documentclass{article}

\usepackage[T1]{fontenc}
\usepackage{microtype}
\usepackage{graphicx}
\usepackage{booktabs}
\usepackage{multirow}
\usepackage{xcolor}
\usepackage{etoolbox}
\usepackage{hyperref}
\usepackage{fontawesome5}

\usepackage[preprint]{icml2026}

\usepackage{amsmath}
\usepackage{amssymb}
\usepackage{mathtools}
\usepackage{amsthm}
\usepackage{enumitem}
\usepackage{placeins}
\usepackage[capitalize,noabbrev]{cleveref}
\crefname{appendix}{Appendix}{Appendices}
\Crefname{appendix}{Appendix}{Appendices}

\newtheoremstyle{obaplain}{0pt}{0pt}{\itshape}{}{\bfseries\color{autonNavy}}{.}{.5em}{}
\newtheoremstyle{obadefinition}{0pt}{0pt}{}{}{\bfseries\color{autonNavy}}{.}{.5em}{}
\theoremstyle{obaplain}
\newtheorem{proposition}{Proposition}
\theoremstyle{obadefinition}
\newtheorem{definition}{Definition}

\newcommand{\Ice}{\mbox{ICEBERG-435k}}
\newcommand{\IceR}{\mbox{ICEBERG-435k-R}}
\newcommand{\IceAF}{\mbox{ICEBERG-435k-AF}}
\newcommand{\Gla}{\mbox{GLACIER-4M}}
\newcommand{\auric}{AURIC}

\newcommand{\auricfull}{\textbf{Au}ton Lab \textbf{R}eference Corpus of \textbf{I}n
Silico Mass Spectra with \textbf{C}onstrained Structural Proximity}

\usepackage{iftex}
\usepackage{tikz}
\usepackage{colortbl}
\usepackage[most]{tcolorbox}
\definecolor{autonCrimson}{HTML}{A6192E}
\definecolor{autonNavy}{HTML}{002B49}
\definecolor{autonSand}{HTML}{D1CCBD}
\colorlet{autonCard}{autonSand!38}
\hypersetup{linkcolor=autonCrimson,citecolor=autonNavy,urlcolor=autonNavy,pdfsubject={Preprint
on structural proximity in spectrum-to-structure prediction}}

\ifXeTeX
\DeclareFontFamily{TU}{lora}{}
\DeclareFontShape{TU}{lora}{b}{n}{<-> "[fonts/Lora-Bold.ttf]:mapping=tex-text"}{}
\newcommand{\display}{\fontencoding{TU}\fontfamily{lora}\fontseries{b}\fontshape{n}\selectfont}
\else
\newcommand{\display}{\normalfont\bfseries}
\fi

\makeatletter
\patchcmd{\abstract}{\large\bf
Abstract}{\large\display\color{autonNavy}Abstract}{}{\errmessage{abstract patch failed}}

\newif\ifoba@rule
\newcommand{\oba@secrule}{\par\nobreak\vskip 2.5pt{\color{autonCrimson}\hrule height .6pt}\nobreak}
\def\oba@star#1{\ifx\relax#1\else#1\oba@secrule\fi}
\def\@sict#1#2#3#4#5#6[#7]#8{\ifnum #2>\c@secnumdepth
  \def\@svsec{}\else
  \refstepcounter{#1}\edef\@svsec{\csname the#1\endcsname}\fi
  \@tempskipa #5\relax
  \ifdim \@tempskipa>\z@
  \begingroup #6\relax
  \@hangfrom{\hskip #3\relax{\color{autonCrimson}\@svsec}\hskip .6em}{\interlinepenalty \@M #8\par}
  \ifoba@rule\oba@secrule\fi
  \endgroup
  \csname #1mark\endcsname{#7}\addcontentsline
  {toc}{#1}{\ifnum #2>\c@secnumdepth \else
    \protect\numberline{\csname the#1\endcsname}\fi
  #7}\else
  \def\@svsechd{#6\hskip #3\@svsec #8\csname #1mark\endcsname
    {#7}\addcontentsline
    {toc}{#1}{\ifnum #2>\c@secnumdepth \else
      \protect\numberline{\csname the#1\endcsname}\fi
  #7}}\fi
\@xsect{#5}}
\def
\section{\@startsection{section}{1}{\z@}{-0.12in}{0.035in}
{\large\display\color{autonNavy}\raggedright\oba@ruletrue\oba@star}}
\def
\subsection{\@startsection{subsection}{2}{\z@}{-0.10in}{0.01in}
{\normalsize\display\color{autonNavy}\raggedright}}
\def\paragraph{\@startsection{paragraph}{4}{\z@}{1.5ex plus
0.5ex minus .2ex}{-1em}{\normalsize\bf\color{autonNavy}}}
\makeatother

\arrayrulecolor{autonNavy}
\tcbset{obacard/.style={enhanced, breakable, frame hidden, boxrule=0pt, colback=autonCard, arc=5pt,
left=6pt, right=6pt, top=3.5pt, bottom=3.5pt, before skip=7pt plus 2pt, after skip=7pt plus 2pt}}
\tcolorboxenvironment{proposition}{obacard}
\tcolorboxenvironment{definition}{obacard}

\newcommand{\corpus}{\mathcal{C}}

\icmltitlerunning{One Bond Away: In Silico Spectra and Analog Recall in De Novo Structure
Elucidation}

\begin{document}

\twocolumn[
  \icmltitle{One Bond Away: In Silico Training Spectra Turn \\
  De Novo Structure Elucidation Into Analog Recall}

  \begin{icmlauthorlist}
    \icmlauthor{Karol Musielinski}{auton,uw}
    \icmlauthor{Fanurs Chi-En Teh}{auton}
    \icmlauthor{Artur Dubrawski}{auton}
  \end{icmlauthorlist}

  \icmlaffiliation{auton}{Auton Lab, Carnegie Mellon University,
  Pittsburgh, PA, USA}
  \icmlaffiliation{uw}{University of Warsaw, Warsaw, Poland}

  \icmlcorrespondingauthor{Karol Musielinski}{kmusieli@cs.cmu.edu}
  \icmlcorrespondingauthor{Chi-En Teh}{fanurs@cmu.edu}
  \icmlcorrespondingauthor{Artur Dubrawski}{awd@cs.cmu.edu}

  \icmlkeywords{mass spectrometry, structure elucidation,
  generalization, data leakage, in silico spectra, benchmark}

  \vskip 0.3in
]

\printAffiliationsAndNotice{}

\begin{abstract}
  MassSpecGym evaluates de novo molecular structure elucidation with experimental
  training and test molecules separated by at least ten bond edits, but simulated
  augmentation can reintroduce close test analogs. In the original ICEBERG augmentation
  corpus distributed with FRIGID, 63.8\% of test molecules have a training neighbor
  within one edit. To measure the effect of this exposure, we removed either all test
  analogs or the same number of molecules at random from a common pool. Across three
  paired MIST training seeds with a fixed structure decoder, mean top-10 recovery fell
  from 12.12\% under random removal to 0.72\% under targeted removal, a difference of
  11.40 percentage points. To support large-scale training while preserving the
  benchmark's structural separation, we introduce \auric{}, comprising 16,794,327
  training entries screened at the ten-edit threshold and 254,511,216 simulated spectra.
  In a fixed-budget comparison, expanding the screened single-simulator pool improved
  fingerprint prediction. On the full corpus, a discrete-flow fingerprint predictor also
  modestly improved mean Tanimoto over MIST, without a consistent gain in structure
  recovery. With a decoder trained on \auric{} structures, both predictors achieved
  top-10 recovery below 1\%, compared with 91.82\% when the same decoder received true
  fingerprints. Spectrum-to-fingerprint inference is therefore the principal recovery
  bottleneck for the studied models. These findings show that structural separation must
  extend to simulated augmentation if benchmark accuracy is to measure generalization.
\end{abstract}

\section{Introduction}
\label{sec:intro}

\begin{figure*}[t]
  \centering
  \includegraphics[width=\textwidth]{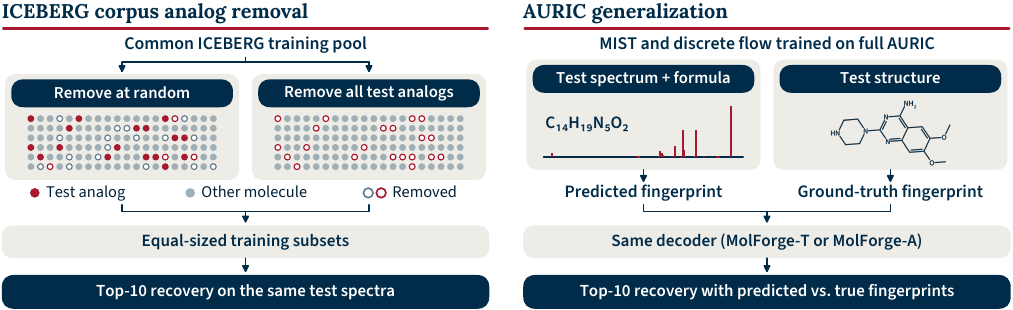}
  \caption{Experiment overview. \textbf{Left.} We train MIST on equal-sized ICEBERG
    subsets formed by removing all test analogs or the same number of molecules at random.
    We compare top-10 recovery on the same test spectra using MolForge-T. \textbf{Right.}
    Each decoder receives either a fingerprint predicted from the test spectrum and formula
  or the true fingerprint computed from the same molecule's structure.}
  \label{fig:design}
\end{figure*}

Tandem mass spectrometry (MS/MS) provides structural information about small molecules,
yet many experimental spectra lack a match in a reference library
\citep{bushuiev_self-supervised_2026}. De novo structure elucidation aims to infer a
molecular graph from a spectrum without a candidate list
\citep{stravs_msnovelist_2022,bohde_diffms_2025,neo_one_2025,han_msbart_2025,qin_msanchor_2026,bohde_frigid_v3_2026,zhao_ms-gpt_2026}.
Hybrid approaches additionally exploit database-derived scaffolds or structures to guide
generation \citep{wang_madgen_2025,manjrekar_generative_2026}.

MassSpecGym evaluates these predictions on test molecules separated from the experimental
training fold by a myopic maximum-common-edge-subgraph (MCES) distance of at least ten
\citep{bushuiev_massspecgym_2024,kretschmer_mces_2025}. One unit of distance is the cost
of adding or deleting a single bond. An encoder can also train on spectra simulated for
molecules outside the benchmark by models such as ICEBERG, GLACIER and FraGNNet
\citep{goldman_generating_2024,wang_neural_2026,wang_glacier_2026,young_fragnnet_2025}.
Those molecules can be closer to the test fold than any molecule in the experimental training fold.

The original FRIGID study used an encoder trained with simulated spectra of molecules
selected for similarity to the test fold. The reported top-1 accuracy with refinement was
18.3\% in that evaluation and 9.1\% in a later evaluation using a different encoder and
augmentation corpus \citep{bohde_frigid_2026,bohde_frigid_v3_2026,liu_massspecgym_2026}.
How much does recovery depend on close training analogs? We test this in the original
pool, varying which molecules we remove while keeping the training procedure and decoder fixed.

We define a test molecule's \emph{exposure} as the MCES distance to its nearest training
molecule and an \emph{analog} as a training molecule at distance below ten. We
distinguish a threshold verdict, which suffices to screen a training corpus, from the
nearest distance, for which our method returns a witness and bounds (\cref{sec:mces}). We
relate these distances to fingerprint prediction and exact structure recovery. Removing
the same number of molecules at random lets us test how much accuracy depends on which
molecules we remove. We also ask how well the molecular formula alone predicts a
fingerprint in the original corpus.

We use two comparisons (\cref{fig:design}). On the original ICEBERG corpus, targeted
removal reduced top-10 recovery at each of three seeds. To probe generalization under the
benchmark separation rule, we built \auric{} and trained MIST and a discrete flow FP
predictor on the full simulated corpus. Although discrete flow improved mean fingerprint
similarity, exact structure recovery remained below 1\% for both architectures. Finally,
we studied the effects of the pool size at fixed training budget.

\section{Background and Related Work}
\label{sec:related}

\paragraph{MassSpecGym in the Wild.} \citet{liu_massspecgym_2026} examined evaluation
practices in 26 previous studies. In a decoder experiment, progressively stricter
fingerprint filtering reduced top-1 accuracy by at most 1.9 percentage points relative to
exact-match exclusion. In an encoder experiment, MIST achieved fingerprint Tanimoto 0.262
with experimental spectra alone and 0.433 with GLACIER augmentation. Adding simulated
spectra for test molecules increased the score to 0.447. Using a simulator trained on all
folds gave 0.449, and combining both interventions gave 0.475. The authors also
documented batch-size sensitivity in the MIST checkpoint distributed with DiffMS
\citep{bohde_diffms_2025}. Their revised comparison reports top-1 accuracies of 3.3\% for
the corrected MIST encoder (MIST 4M-aug) with MolForge \citep{neo_one_2025} and 9.1\%
with FRIGID and refinement. MS-GPT reports 10.2\% with the same MIST encoder
\citep{zhao_ms-gpt_2026}.

We examine two quantities that complement the audit: the fraction of test molecules with
a confirmed training analog under the benchmark's graph metric and the dependence of
structure recovery on distance to that analog.

\paragraph{Other evaluations of the benchmark.} \citet{gupta_confronting_2026} show that
retrieval benchmarks in this field can be solved without the spectrum; the formula lookup
of \cref{sec:formula} is the corresponding control for generation.
\citet{oga_critical_2026} show that single-linkage clustering at MCES 10, the rule behind
the split, merges 95.5\% of 227,690 library molecules into one component, and that
molecule pairs at distance $\geq 10$ can have identical fingerprints.
\citet{kretschmer_mces_2025}, who introduced the distance, document how unevenly spectral
libraries cover the space of known molecules.

\paragraph{In silico spectra as training data.} Predicted spectra have long been used to
search structure databases \citep{duhrkop_csi_2015,wang_cfm-id_2021}, and are now used as
training data for encoders \citep{goldman_annotating_2023,bohde_frigid_v3_2026} and for
joint spectrum--molecule models, where pretraining on in silico spectra of molecules
screened against the test fold roughly doubled the mean reciprocal rank of retrieval
\citep{musielinski_separability_2026}. Training on a simulator's output and subsequent
evaluation on experimental spectra is a form of sim-to-real transfer
\citep{tobin_domain_2017}. We examine how the choice of molecules for simulation affects
this evaluation.

\paragraph{Train--test similarity.} Across several areas of machine learning, models
perform better on test examples that resemble their training data
\citep{kapoor_leakage_2023}. Our design follows two precedents: removal of the most
influential training examples, compared with random removal \citep{feldman_what_2020},
and removal of the pretraining images most similar to the test sets, after which CLIP
loses at most 10.8\% of its accuracy \citep{mayilvahanan_clip_2024}. In molecular and
structural biology, accuracy is commonly reported by similarity to the training set
\citep{sheridan_similarity_2004,buttenschoen_posebusters_2024,skrinjar_cofolding_2026}.

\section{In Silico Spectra and the Split}
\label{sec:theory}

Let $p_\theta(s \mid m, \kappa)$ be the distribution of the experimental spectrum of
molecule $m$ acquired under conditions $\kappa$ (adduct, collision energy, instrument),
where $\theta$ parameterizes the fragmentation process. The benchmark provides a train
fold $D$ of experimental pairs and a test fold whose molecules are at MCES $\geq 10$ from
the molecules of $D$. A simulator is a conditional distribution $q_\phi(s \mid m,
\kappa)$ with parameters $\phi$ fitted to some data. An in silico training set is a list
of molecules $\corpus$ with spectra $\tilde S_{\corpus} = \{\tilde s_{c,j}\}$, where
$\tilde s_{c,j} \sim q_\phi(\cdot \mid c, \kappa_j)$ independently.

Under a perfect simulator, training on simulated spectra of a molecule is statistically
equivalent to training on its experimental spectra. Consequently, simulation does not, in
itself, mitigate the effects of structural proximity between training and test molecules.

\begin{proposition}[Preservation of augmentation effects]
  \label{prop:preservation}
  Fix the experimental training and test observations, a training procedure, and an
  evaluation statistic in $[0,1]$. Let $R_p(C)$ and $R_q(C)$ denote its expected value
  after augmenting training with conditionally independent experimental or simulated
  spectra of molecules in $C$, respectively, under identical acquisition conditions and
  sample counts.
  For two augmentation corpora $C_1,C_2$, define
  $\Delta_r = R_r(C_1)-R_r(C_2)$ for $r\in\{p,q\}$.
  Under a perfect simulator, $q_\phi=p_\theta$,
  \begin{equation}
    \Delta_q = \Delta_p.
  \end{equation}
  More generally,
  \begin{equation}
    |\Delta_q-\Delta_p|
    \leq \varepsilon(C_1)+\varepsilon(C_2),
  \end{equation}
  where $\varepsilon(C)$ is the total variation distance between the joint distributions
  of the additional experimental and simulated spectra.
\end{proposition}

Thus, under perfect simulation, the effect of including close test analogs is independent
of whether their spectra are measured or simulated. The structural separation criterion
should therefore extend to simulated augmentation. How much existing, imperfect
simulators preserve this effect is an empirical question.

\begin{proposition}[Information available from the augmentation corpus]
  \label{prop:info}
  Let $M^\ast$ be a test molecule and $S^\ast$ its experimental spectrum, and let $G =
  (\corpus, \phi, \tilde S_{\corpus})$ be an in silico training set with its simulator,
  where $\tilde S_{\corpus}$ is generated from $(\corpus, \phi)$ and independent noise. Then
  \begin{equation}
    \begin{split}
      I(M^\ast; G \mid S^\ast) \;\leq\;& I(M^\ast; \theta \mid S^\ast) + I(M^\ast; \phi
      \mid S^\ast, \theta) \\
      &+ I(M^\ast; \corpus \mid S^\ast, \theta, \phi).
    \end{split}
    \label{eq:info}
  \end{equation}
\end{proposition}

The bound distinguishes three sources of information: the fragmentation law $\theta$,
treated as random across possible data-generating processes, the learned simulator
parameters $\phi$, and the selection of augmentation molecules $\corpus$. The latter two
terms vanish under $M^\ast\perp\!\!\!\perp\phi\mid(S^\ast,\theta)$ and
$M^\ast\perp\!\!\!\perp\corpus\mid(S^\ast,\theta,\phi)$, respectively. Neither condition
guarantees the other: a simulator trained exclusively on the experimental training fold
can generate spectra of close test analogs, while a structurally screened corpus can
inherit information through a simulator exposed to the test fold.

Dependence on the test fold is not inherently problematic. Screening and enrichment both
introduce such dependence, but serve fundamentally different purposes: the former
enforces a prescribed structural separation, whereas the latter can concentrate training
data around the evaluation molecules. The information bound identifies possible channels
of dependence rather than determining their effect on predictive accuracy.

Our experimental design isolates the contribution of corpus composition by holding the
simulator fixed. In the ICEBERG intervention, both arms draw from the same archive,
differing in the selection of augmentation molecules rather than their simulation
procedure. Similarly, the AURIC size comparison uses a single simulator to isolate the
effect of expanding the screened molecular pool. These controlled comparisons distinguish
the effects of structural proximity and molecular coverage from those of simulator
fidelity and training provenance.

\section{Exposure and Its Measurement}
\label{sec:method}

\subsection{Definitions}

\begin{figure}[t]
  \centering
  \includegraphics[width=\columnwidth]{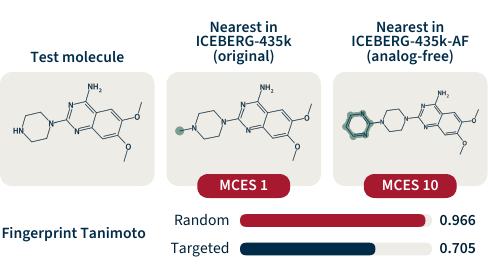}
  \caption{Test molecule and nearest training structures before and after targeted analog
    removal. MCES labels give the verified distances to the test graph. Shading marks atoms
    outside a common substructure. The bottom row scores MIST's predicted fingerprint
    against the test molecule's fingerprint, averaged over its two spectra and three seeds
  per removal rule (\cref{sec:removal}).}
  \label{fig:examples}
\end{figure}

We represent each molecule as an undirected graph with vertices corresponding to heavy
atoms, labeled by their elements, and edges corresponding to chemical bonds, weighted by
bond order (1, 1.5 for aromatic, 2, or 3). Structural dissimilarity is measured by the
myopic maximum common edge subgraph (MCES) distance $d(G,G')$ of
\citet{kretschmer_mces_2025}. The distance minimizes the total cost of unmatched bonds
and differences in bond order over all partial, injective atom mappings that preserve
element identity. An unmatched bond contributes its order to the cost, while a matched
pair contributes the absolute difference in bond orders. We call one unit of distance an
\emph{edit}, as the addition or deletion of a single bond costs one edit
(\cref{fig:examples}), while substituting a singly bonded terminal atom with an atom of a
different element costs at most two. MassSpecGym requires a minimum pairwise MCES
distance of ten between molecules in different folds.

\begin{definition}[Exposure]
  Let $\corpus$ be the set of molecules on which a component of a system was trained. The
  exposure of a test molecule $m$ to $\corpus$ is $e_{\corpus}(m) = \min_{c \in \corpus}
  d(m, c)$. A molecule $c \in \corpus$ with $d(m, c) < 10$ is an \emph{analog} of $m$,
  and $\corpus$ is \emph{analog-free} if it contains no analog of any test molecule.
\end{definition}

Let $h_f(s) \in \{0, 1\}$ indicate that system $f$ returns the molecule $m(s)$ of test
spectrum $s$ among its first $k$ candidates. The \emph{response} of $f$ is
\begin{equation}
  r_f(e) = \mathbb{E}\,[\,h_f(s) \mid e_{\corpus}(m(s)) = e\,],
\end{equation}
with the expectation over test spectra. With $p_{\corpus}$ the distribution of exposure
over test spectra, the law of total expectation gives the top-$k$ accuracy as
\begin{equation}
  \mathrm{Acc}(f, \corpus) = \sum_{e} p_{\corpus}(e)\, r_f(e).
  \label{eq:decomposition}
\end{equation}
The distribution $p_{\corpus}$ measures how often each distance occurs. The response
$r_f$ measures model accuracy among test spectra at that distance. Each trained component
of a system has its own training set and exposure; we study the exposure of the encoder's
set and vary the decoder separately (\cref{sec:decoder}).

\subsection{Threshold Screening and Nearest-Distance Intervals}
\label{sec:mces}

Screening a corpus requires comparisons with up to $|\corpus|\times 2{,}997$
test--training pairs. Three admissible lower bounds eliminate most pairs before integer
programming. We evaluate the bounds in blocks using matrix products and degree-vector
distances. Let the class of an edge be the unordered pair of elements at its endpoints,
let $a_\ell$ and $b_\ell$ be the numbers of edges of class $\ell$ in $G$ and $G'$, and
let $a_{\ell w}$ and $b_{\ell w}$ count the edges of class $\ell$ and weight $w$. $B_1$
sums, over classes, the weight of the $a_\ell - \min(a_\ell, b_\ell)$ lightest edges of
the class in $G$ and of the $b_\ell - \min(a_\ell, b_\ell)$ lightest in $G'$. $B_2 =
\bigl|\,|E| - |E'|\,\bigr| + \tfrac12\bigl(\min(|E|, |E'|) - \sum_{\ell, w} \min(a_{\ell
w}, b_{\ell w})\bigr)$. $B_3$ is the degree bound of \citet{kretschmer_mces_2025}.

\begin{proposition}
  \label{prop:bounds}
  For all molecular graphs $G$ and $G'$, $\max(B_1, B_2, B_3) \leq d(G, G')$.
\end{proposition}

A lower bound of at least ten rules out an analog pair (\cref{app:mces}). The other pairs
are passed to the reference implementation of \citet{kretschmer_mces_2025}, which applies
a tighter and costlier bound and then solves the integer program, with time limits that
escalate from 60 to 7,200 seconds. A molecule is classified as an analog when a matching
of cost below 10 is found, and is retained as analog-free when every one of its pairs has
a lower bound or a solver verdict of $d \geq 10$.

For the 6,501,694 distinct graphs of the first part of \auric{} (\cref{sec:corpora}) the
three bounds decide 96.8\% of the $1.95 \times 10^{10}$ pairs. Among the 588 million
pairs examined before each molecule received its verdict, the tighter bound decides 544
million and the integer program 44 million, in 8,704 CPU-hours.

Screening answers whether a molecule is an analog; the response curve needs the distance
itself. For each of the training sets in \cref{tab:intervals}, we compute a
per-test-molecule interval $[\underline{e}, \overline{e}]$ that contains the exposure:
$\overline{e}$ is the smallest cost of a feasible matching found for any training
molecule, and $\underline{e}$ is the smallest lower bound over the set. The two coincide
for 2,911 of the 2,997 test molecules under \Ice{} in \cref{sec:audit}. We stratify by
$\overline{e}$. A test molecule in the stratum $\overline{e} \geq 10$ is one for which no
analog was found; the absence of an analog is established only where $\underline{e} \geq
10$ (\cref{tab:intervals}).

A threshold count has two relevant denominators. Corpus construction counts training
entries. A single witness anywhere in the test fold suffices to exclude an entry.
Benchmark evaluation counts test graphs and asks whether the augmentation set contains a
neighbor of each graph. Many excluded training entries can be neighbors of one test
graph, and one entry can be a neighbor of several. The release-assembly counts in
\cref{sec:corpora} and the test-coverage counts in \cref{sec:audit} therefore answer
different questions.

\subsection{Interventions on the Training Set}
\label{sec:intervention}

Distance strata can differ in molecular size and composition. Our intervention begins
with 435,079 ICEBERG entries and applies the same connectivity, fingerprint and
plausibility checks to both arms. The resulting pool has 426,903 entries. In the targeted
arm, MCES screening removes all 73,601 confirmed analogs. In each random arm, uniform
sampling removes 73,601 entries from the same pool. Both retain 353,302 entries. We pair
three encoder seeds across arms and keep the decoder fixed. In order of training seed,
the random controls retain 60,917, 60,980 and 60,965 confirmed analogs and contain
1,892,135, 1,891,925 and 1,892,220 simulated spectra.

Removing individual spectra could leave other acquisition conditions for the same
molecule in training. Grouping spectra by source molecule removes all such records
together. The numbers of available spectra differ slightly between arms because the
release contains different numbers of records per molecule.

\section{Training Sets and \auric{}}
\label{sec:corpora}

\begin{table*}[t]
  \caption{Augmentation corpora and their test-fold constraints. The spectra column
    counts simulated spectra. The ICEBERG subsets retain all spectra of each selected
  molecule. The three prescreened random draws contain 1,891,925 to 1,892,220 spectra.}
  \label{tab:corpora}
  \centering\fontsize{8.45}{10}\selectfont
  \setlength{\tabcolsep}{2.3pt}
  \begin{tabular*}{\textwidth}{@{\extracolsep{\fill}}llrlrl@{}}
    \toprule
    Name & Source of molecules & Molecules & Test-fold constraint & Spectra & Simulator \\
    \midrule
    \Ice{} (original) & PubChem, similar to test molecules & 435,079 & distinct
    connectivity & 2,333,510 & ICEBERG \\
    \IceR{} (random) & audit subset of \Ice{} & 353,302 & distinct connectivity &
    1,894,895 & ICEBERG \\
    ICEBERG (random arm) & prescreened random subset & 353,302 & common exclusions &
    $\simeq$1.89M & ICEBERG \\
    \IceAF{} (analog-free) & \Ice{} without analogs & 353,302 & MCES $\geq 10$ &
    1,912,525 & ICEBERG \\
    \midrule
    \Gla{} & MassSpecGym 4M set & 3,922,525 & MCES $> 2$ & 78,450,500 & GLACIER \\
    \auric{} & public collections & 16,794,327 & MCES $\geq 10$ & 254,511,216 & GLACIER, FraGNNet \\
    \bottomrule
  \end{tabular*}
\end{table*}

\Cref{tab:corpora} distinguishes the corpus used for the intervention, the published
comparator and the screened resource introduced here.

\paragraph{\Ice{}.} The in silico set distributed with the encoder training code of
FRIGID: 2,333,510 spectra of 435,079 PubChem molecules simulated with ICEBERG
\citep{goldman_generating_2024}. Its molecules were selected for structural similarity to
the test molecules, and exact matches were removed by the first block of the InChIKey
\citep[Appendix B.2.3]{bohde_frigid_v3_2026}. We use the distributed molecule list as the
sampling frame for the intervention (\cref{sec:removal}). \IceAF{} is the set without the
81,777 molecules (18.8\%) that are analogs or fail the rules applied in the construction
of \auric{}, and \IceR{} is the set without 81,777 molecules drawn at random.

\paragraph{\Gla{}.} The revised FRIGID evaluation used MIST 4M-aug. The published
augmentation set retained 3,922,525 molecules after excluding two whose formula counts
exceeded the encoder representation. The source collection excludes test neighbors at
MCES $\leq 2$. The published protocol used a train-fold simulator and 20 spectra per
molecule \citep{liu_massspecgym_2026,bohde_frigid_v3_2026}.

\paragraph{\auric{}.}
The \auricfull{} (\auric{}) extends the simulation corpus introduced by
\citet{musielinski_separability_2026}, combining MOSES, COCONUT, DSSTox, HMDB and the two
MassSpecGym molecule collections
\citep{polykovskiy_moses_2020,sorokina_coconut_2021,grulke_dsstox_2019,wishart_hmdb_2022}
with ChEMBL, ChEBI, MINE and 23 additional structure collections
\citep{zdrazil_chembl_2024,hastings_chebi_2016,jeffryes_mines_2015,xie_csu-ms2_2025}.
Following deduplication, plausibility checks and MCES screening, we retain 16,794,327
training entries and release 536,670 excluded analogs separately. Despite strict global
structural separation, \auric{} covers 98.2\% of the distinct radius-two Morgan
environments in the test molecules, compared with 59.2\% for the experimental training
fold, providing a basis for studying compositional generalization.

Motivated by domain randomization \citep{tobin_domain_2017}, we employ two simulators
with complementary inductive biases, GLACIER and FraGNNet. Across 40,000 matched
predictions, only 14.4\% of their combined fragment peaks are shared at a common 1\%
intensity floor. Together, they recover 68.8\% of experimental fragment intensity on
validation spectra, compared with 54.1\% and 64.5\% individually. We further diversify
fragmentation patterns by simulating eight normalized collision energies representative
of experimental acquisition conditions, increasing fragment coverage relative to a single
intermediate energy by factors of 3.6 and 1.7, respectively.

The resulting corpus comprises 254,511,216 simulated spectra, providing large-scale
supervision for structural generalization and simulation-to-experiment transfer.
Construction and characterization details are provided in \cref{app:auric}.
For code and data, see\enspace\href{https://github.com/autonlab/msms-auric}
{\faGithub\enspace\texttt{autonlab/msms-auric}}.

\begin{table}[t]
  \centering\small
  \caption{AURIC training coverage. All listed spectra passed preprocessing. Each
  model-specific structure has eight spectra. A training entry may occur in both columns.}
  \label{tab:streamcoverage}
  \setlength{\tabcolsep}{3pt}
  \begin{tabular*}{\columnwidth}{@{\extracolsep{\fill}}lrr@{}}
    \toprule
    & GLACIER & FraGNNet \\
    \midrule
    Training entries covered & 16,663,686 & 15,741,189 \\
    Distinct structures simulated & 16,663,629 & 15,150,273 \\
    Simulated spectra & 133,309,032 & 121,202,184 \\
    Precursor-only annotations & 174 & 281 \\
    \bottomrule
  \end{tabular*}
\end{table}

\section{Experiments}
\label{sec:experiments}

\paragraph{Benchmark and metrics.} MassSpecGym 1.5 has 194,119 training, 19,429
validation and 17,556 test spectra; the test spectra belong to 2,997 distinct molecular
graphs. A prediction is an exact match if the first block of its InChIKey, a hash of the
molecular connectivity, equals that of the target, so stereochemistry is ignored. We
report top-$k$ accuracy over spectra, the benchmark's convention, and the Tanimoto
similarity (Jaccard index) between the predicted and the true 4,096-bit Morgan
fingerprint. Intervals use the 2.5th and 97.5th percentiles of 10,000 paired bootstrap
samples of the 2,997 stereo-free graphs (seed 42). Each sampled graph retains all its
spectra and fitted-model predictions. All systems receive the ground-truth molecular
formula unless stated otherwise, which places them in the formula track of the benchmark.

\paragraph{Encoders.}
We adopt the MIST architecture distributed with FRIGID
\citep{goldman_annotating_2023,bohde_frigid_v3_2026}. A transformer encodes the molecular
formula and spectral peaks annotated with candidate fragment subformulas, followed by
successive refinement layers that predict a 4,096-bit Morgan fingerprint. The training
objective minimizes the cosine distance between predicted and ground-truth fingerprints
at multiple resolutions.

To ensure comparability across augmentation corpora, we fix the training budget at 150
epochs, each comprising all 194,119 experimental training spectra and 2,232,368 simulated
spectrum presentations. This allows us to vary the diversity of the simulated training
data without changing the amount of supervision. For \auric{}, we cycle through shuffled
spectral records without replacement, ensuring that every full-corpus run encounters all
254,511,216 simulated spectra before revisiting any. Architectural hyperparameters,
sampling procedures and checkpoint selection are detailed in \cref{app:models}.

\paragraph{A conditional flow for fingerprint prediction.} A test molecule can contain
familiar atom environments in a combination absent from training. Its fingerprint bits
also carry information about one another because the atom environments overlap. In
experiments with a hierarchical grammar, diffusion models learned rules for combining
features into previously unseen examples \citep{favero_compositional_2025}. We ask
whether a model can use the substructures it has already inferred to predict other
fingerprint bits when close training analogs are absent. We adapt discrete flow matching
\citep{gat_discrete_2024} to this conditional prediction task. A transformer observes the
current state of all 4,096 bits and the encoded spectrum at each step, so evidence for
one bit can change the prediction for another. We compare it with MIST on the full
two-simulator \auric{} corpus with equal numbers of training presentations
(\cref{sec:floor,app:models}).

Let $y_i$ indicate the presence of substructure bit $i$ and $\pi_i$ be its frequency in
the training mixture. At time $t$ the training state inherits the target bit with
probability $t$ and otherwise draws from $\mathrm{Bernoulli}(\pi_i)$. Early states
therefore resemble sparse fingerprints sampled from the training frequencies. Later
states contain more of the target. The network learns to predict $y_i$ given this
partially specified fingerprint, the spectrum and $t$. A learned correction to the
independent-bit posterior can use evidence from other bits and from peaks associated with
candidate fragments. Grouping bits into tokens reduces the length of the attention
sequence. Neighboring bit indices need not denote chemically similar environments.

To ensure a fair comparison, we use the same procedure to construct binary fingerprints
from the bitwise predictions of both architectures. Rather than applying a fixed
threshold independently to each bit, we select the set of active bits that maximizes the
expected Tanimoto similarity to the unknown target fingerprint, assuming independent
Bernoulli marginals. This accounts for the dependence of the Tanimoto objective on the
number of predicted active bits, making the decision rule particularly suitable for
sparse fingerprints. The derivation and computational costs are provided in \cref{app:models}.

\paragraph{Decoders.}
We use two instances of MolForge \citep{neo_one_2025}, differing in their training
corpora. MolForge-T, trained on the Tanimoto-filtered collection of 2.45 million
molecules, is fixed across encoder comparisons. MolForge-A is trained from scratch on
\auric{}. Both models translate 4,096-bit molecular fingerprints into SMILES strings
using beam search with a width of ten. To attribute errors to the specific step that
introduces them, we additionally evaluate the decoders on ground-truth fingerprints.

\subsection{Exposure of the Test Fold}
\label{sec:audit}

\begin{table*}[t]
  \caption{Exposure of 2,997 MassSpecGym test molecules. Each augmentation set is
    evaluated together with the experimental training fold. MCES percentages count test
    molecules with a verified neighbor at the specified distance. Inequalities in the
    Median column indicate certified bounds. The last column gives the share with a
  training neighbor at ECFP4 (2,048-bit) Tanimoto $\geq 0.7$.}
  \label{tab:audit}
  \centering\small
  \setlength{\tabcolsep}{6pt}
  \begin{tabular*}{\textwidth}{@{\extracolsep{\fill}}lrrrrr@{}}
    \toprule
    & & \multicolumn{3}{c}{Nearest training molecule (MCES)} & Tanimoto \\
    \cmidrule(lr){3-5}
    Training set & Molecules & $\leq 1$ & $< 10$ & Median & $\geq 0.7$ \\
    \midrule
    Train fold (experimental spectra) & 25,046 & 0\% & 0\% & $\ge 12$ & 5.2\% \\
    \Ice{} (original) & 435,079 & 63.8\% & 98.7\% & 1.0 & 92.0\% \\
    \IceR{} (random) & 353,302 & 59.8\% & 98.5\% & 1.0 & 90.1\% \\
    \IceAF{} (analog-free) & 353,302 & 0\% & 0\% & 10.0 & 53.9\% \\
    \Gla{} & 3,922,525 & 0\% & $\geq 79.0\%$ & $\le 5$ & 54.4\% \\
    \auric{} & 16,794,327 & 0\% & 0\% & 10.0 & 38.4\% \\
    \bottomrule
  \end{tabular*}
\end{table*}

\Cref{tab:audit} gives the exposure of the test fold. With experimental spectra alone,
the median nearest distance is between 12.0 and 13.5 edits. With \Ice{}, it is exactly
one edit. For 1,887 test molecules (63.0\%) the best witness is one edit away, and for 24
it is at distance 0: these molecules have the heavy-atom graph and bond orders of the
test molecule and differ in hydrogen count or formal charge, which the heavy-atom MCES
representation omits. Distinct InChIKeys can therefore be at distance zero. An analog
exists for at least 2,957 test molecules (98.7\%; for 14 none exists, and 26 are
undecided), and at least 73,601 of the 435,079 molecules (16.9\%) are analogs of a test molecule.

\Gla{} excludes neighbors within two edits. We found a neighbor less than ten edits away
for 2,368 of the 2,997 test graphs (79.0\%). Additional graphs may have neighbors beyond
those we checked. The two-edit exclusion and the verified matches bound the median
nearest distance between 2.5 and 5.0 edits (\cref{app:mces}).

\begin{figure}[t]
  \centering
  \includegraphics[width=\columnwidth]{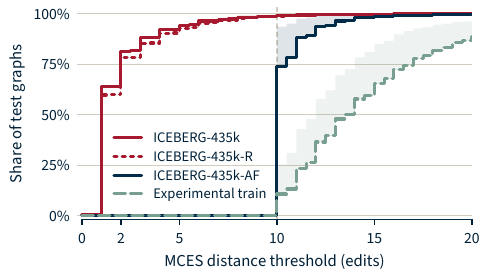}
  \caption{Cumulative structural coverage of 2,997 test graphs. At threshold $x$, the
    line counts graphs whose nearest-distance upper bound is at most $x$. The shaded region
  extends to the fraction whose lower bound is at most $x$.}
  \label{fig:coverage}
\end{figure}

\Cref{fig:coverage} shows how test coverage changes with the distance threshold. In the
filtered ICEBERG set, 2,209 test graphs have a nearest neighbor at exactly ten edits. In
each case a witness attains the lower bound established by the screen. In the
experimental training fold, the median nearest distance is at least two edits higher.
Consequently, two corpora that both pass the benchmark's separation rule can present
different generalization problems, even at the same threshold. With full AURIC and the
experimental training fold, we found neighbors at ten edits for 2,349 test graphs. The
screen rules out closer neighbors, so the median nearest distance is exactly ten.

\paragraph{Two criteria for an analog.} \citet{liu_massspecgym_2026} name Tanimoto $\geq
0.7$ and MCES $< 10$ as criteria for an analog and filter by the first, expecting either
to suffice. On \Ice{} the two select different molecules (\cref{tab:calibration}). Of the
73,601 molecules at MCES $< 10$ from a test molecule, 48.0\% have a Tanimoto similarity
of at least 0.7 to any test molecule (ECFP4 fingerprints, as in their experiments); a
filter at that threshold would keep the other 38,237. For 137 test molecules the closest
training witness we found is within one edit and would pass the Tanimoto filter. Within
two edits, the count rises to 256. Conversely, after every molecule at MCES $< 10$ is
removed, 53.9\% of test molecules still have a training molecule at Tanimoto $\geq 0.7$,
about as many as under \Gla{} (54.4\%).

\subsection{Targeted and Random Analog Removal}
\label{sec:removal}

Our primary metric is the reduction in top-10 accuracy caused by targeted rather than
random removal. Averaged across three seeds, the reduction was 11.40 percentage points
(9.49--13.61) over 17,556 test spectra, and 11.56 points when weighting test molecules
equally. Individual seed differences ranged from 11.28 to 11.57 points
(\cref{tab:causal}). Top-1 accuracy decreased by 7.73 points (6.23--9.59), while
fingerprint Tanimoto decreased by 0.194 (0.181--0.207), indicating that the degradation
originates at least partly in fingerprint prediction. The bootstrap intervals capture
uncertainty across test molecules, while the three paired runs additionally capture
variation in model initialization and random subset selection.

\begin{table}[t]
  \centering\small
  \caption{Top-10 recovery (\%) under size-matched ICEBERG removal. Each seed is paired
    across arms. The final column averages the three seeds, and the last row gives
  differences in percentage points.}
  \setlength{\tabcolsep}{3.7pt}
  \label{tab:causal}
  \begin{tabular*}{\columnwidth}{@{\extracolsep{\fill}}lrrrr@{}}
    \toprule
    Removal rule & Seed 1 & Seed 2 & Seed 3 & Mean \\
    \midrule
    Random & 12.24 & 11.97 & 12.14 & 12.12 \\
    Targeted (analog-free) & 0.67 & 0.69 & 0.80 & 0.72 \\
    Random $-$ targeted & 11.57 & 11.28 & 11.34 & 11.40 \\
    \bottomrule
  \end{tabular*}
\end{table}

\subsection{Dependence on Initial Structural Proximity}
\label{sec:curve}

\begin{figure}[t]
  \centering
  \includegraphics[width=\columnwidth]{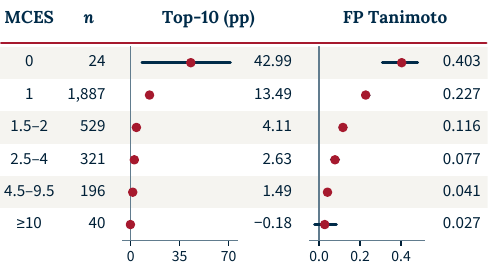}
  \caption{Differences between random and targeted removal by nearest-distance upper
    bound (rows, in edits). Horizontal lines represent 95\% molecule-level bootstrap
  intervals. Positive values indicate better performance under random removal.}
  \label{fig:paired}
\end{figure}

We grouped test molecules by their nearest-distance upper bound in the original ICEBERG
pool, before removal. The difference in top-10 recovery was largest when a close neighbor
was present (\cref{fig:paired}). It was 13.49 points for molecules with a witness one
edit away, 4.11 points at 1.5--2 edits and 1.49 points at 4.5--9.5 edits. The estimate at
zero distance was 42.99 points, but only 24 graphs contributed and the interval was wide
(8.09--71.34). The last stratum contains 40 graphs, including 26 with unresolved analog
status. Its difference was $-0.18$ points ($-0.69$ to 0.00). \Cref{tab:strata} presents
the detailed results.

The 2,440 test graphs with a confirmed training neighbor within two edits account for
15,141 spectra (86.2\%) but 96.6--97.6\% of successful top-10 predictions under random
removal. Moreover, the larger performance reductions observed within the closest distance
strata indicate that recovery depends more strongly on the presence of training analogs
when those analogs are structurally closer to the target.

\subsection{Information from the Molecular Formula}
\label{sec:formula}

The encoder receives the precursor molecular formula alongside the spectrum. In the
presence of structurally related training molecules, the formula alone may provide
substantial information about the target fingerprint. To quantify this contribution, we
construct a formula-based lookup using the experimental training structures and the
specified ICEBERG augmentation corpus. For each query, we retrieve all training entries
with the same molecular formula and average their fingerprints. When no exact formula
match exists, we retain all entries minimizing the sum of absolute differences in
elemental counts. The predicted fingerprint comprises bits whose empirical frequency
within this group exceeds a threshold calibrated on the experimental validation fold.

In the original corpus, 93.6\% of test graphs have at least one formula match. A median
lookup group has 14 entries. The resulting mean fingerprint Tanimoto is 0.369, compared
with 0.288 from a uniformly random molecule from the same group
(\cref{tab:formulacontrol}). Thus, aggregating structural features shared across
molecules of similar composition is more informative than copying an individual training
fingerprint. After analog removal, formula coverage remains at 83.3\%, yet mean Tanimoto
falls to 0.222. This reduction demonstrates how structural proximity strengthens the
predictive information available from the molecular formula alone, without observing any
fragmentation peaks.

\begin{table}[t]
  \centering\small
  \caption{Formula-only control. Tanimoto is averaged equally over the 2,997 test graphs.
    The final column chooses the group member most similar to the true fingerprint and
  requires knowledge of the target.}
  \label{tab:formulacontrol}
  \setlength{\tabcolsep}{3pt}
  \begin{tabular*}{\columnwidth}{@{\extracolsep{\fill}}lrrr@{}}
    \toprule
    Augmentation & Lookup & Random & Best \\
    \midrule
    \Ice{} (original) & 0.369 & 0.288 & 0.580 \\
    \IceAF{} (analog-free) & 0.222 & 0.161 & 0.240 \\
    \bottomrule
  \end{tabular*}
\end{table}

\subsection{Generalization on Full \auric{}}
\label{sec:floor}

Both MIST and the discrete flow encoder were trained with the same number of examples
from the two AURIC streams. The flow improved mean FP Tanimoto over MIST by 0.0091 at
seed 1 and 0.0011 at seed 2. The mean difference was 0.0051 (95\% interval
0.0014--0.0090). This modest gain did not translate to higher top-10 accuracy with either
decoder (\cref{tab:floor}). The flow-minus-MIST difference was $-0.18$ points ($-0.59$ to
$+0.14$) with MolForge-T and $-0.15$ ($-0.45$ to $+0.11$) with MolForge-A (\cref{tab:fullseeds}).

\begin{table*}[t]
  \centering\small
  \caption{Encoder results on MassSpecGym. Full AURIC denotes both released training
    streams. The two FraGNNet rows use one stream. Fingerprint Tanimoto is averaged over
    spectra. Accuracy at ranks 1 and 10 is in percent. Two-seed rows report means. Dashes
  indicate decoder combinations outside the planned comparison.}
  \label{tab:floor}
  \begin{tabular*}{\textwidth}{@{\extracolsep{\fill}}llclll@{}}
    \toprule
    Training corpus & Encoder & Seeds & FP Tanimoto & MolForge-T @1 / @10 & MolForge-A @1 / @10 \\
    \midrule
    \Gla{} (released) & MIST 4M-aug & frozen & 0.4331 & 4.28 / 6.34 & --- \\
    \auric{}, FraGNNet sample & MIST & 1 & 0.3027 & 0.06 / 0.10 & --- \\
    \auric{}, full FraGNNet & MIST & 1 & 0.3291 & 0.28 / 0.71 & --- \\
    \auric{}, full & MIST & 1, 2 & 0.3388 & 0.44 / 0.60 & 0.45 / 0.67 \\
    \auric{}, full & Discrete flow & 1, 2 & 0.3439 & 0.15 / 0.42 & 0.24 / 0.52 \\
    \bottomrule
  \end{tabular*}
\end{table*}
Holding the simulator fixed, MIST improved from 0.3027 to 0.3291 Tanimoto when the
FraGNNet pool increased from 353,302 to 15,150,273 structures. The paired gain was 0.0265
(0.0201--0.0335). Top-10 recovery through MolForge-T rose from 18 to 125 of 17,556
spectra. Both fits saw 334,855,200 simulated examples, indicating that greater diversity
is beneficial even under a fixed training budget. Training on both simulators further
improved mean fingerprint Tanimoto to 0.3388, although top-10 recovery decreased slightly
from 0.71\% to 0.60\%. Therefore, the effects of simulator diversity remain unresolved.

\subsection{Structure Recovery from True Fingerprints}
\label{sec:decoder}

With true fingerprints, MolForge-T returned the target in its first ten candidates for
85.4\% of test spectra. MolForge-A ranked the target first for 14,322 of 17,556 spectra
(81.58\%) and in its top ten for 16,120 (91.82\%, 95\% interval 89.92--93.52). Giving
MolForge-A a predicted fingerprint from a full-AURIC encoder instead yielded 78--130
top-10 matches per fit (\cref{tab:fullseeds}). These results suggest that the quality of
the input fingerprint accounts for most of the observed recovery gap.

Morgan fingerprints encode local atom environments, so distinct molecular graphs can
share a fingerprint. Filtering the ICEBERG pool reduced the number of test graphs with a
fingerprint match from 168 to zero, although seven test graphs still have a match in the
experimental training fold.

Every top-10 match obtained from a predicted fingerprint was also recovered from the true
fingerprint for the same spectrum. Between 15,990 and 16,042 additional spectra per fit
were recovered only from the true fingerprint. Even with true fingerprints, 1,436 spectra
yielded no top-10 match. Fingerprint ambiguity and the finite beam size used by the
decoder thus remain a bottleneck even if encoder predictions improve.

\subsection{Context for the GLACIER-4M Comparison}
\label{sec:corrected}

Our evaluation of the released MIST 4M-aug checkpoint reproduced its published
fingerprint Tanimoto of 0.433 \citep{liu_massspecgym_2026}. With its
validation-calibrated threshold of 0.187902, we measured 0.43308 on the aligned fold and
6.34\% top-10 recovery with MolForge-T. Its training corpus and fingerprint decision rule
differ from those used for the full-AURIC encoders. Among 3,755,380 prescreened AURIC
entries from the same source, 117,317 (3.12\%) had a confirmed test analog and 3,638,063
passed the threshold. \Cref{tab:audit} reports coverage from the other direction,
counting test graphs with a verified 4M neighbor.

\section{Discussion}
\label{sec:discussion}

\paragraph{Interpreting exact matches.} Removing close neighbors reduced recovery. To
trace how a model used a particular neighbor, we would need to examine individual
predictions. Close neighbors may be expected in a search for derivatives of known
metabolites \citep{manjrekar_generative_2026}. For a search farther from known chemistry,
the screened AURIC results give a more relevant estimate. With both encoder and decoder
structures screened, fewer than one in a hundred spectra yielded an exact top-10 match.

\paragraph{Reporting.} Overall accuracy combines the prevalence of each training distance
with the model's accuracy at that distance (\cref{eq:decomposition}). Reporting the
selection rule for each trained component, stratum sizes and unresolved distances allows
readers to interpret both quantities.

\paragraph{Interpreting a change in fingerprint similarity.} Flow improved mean Tanimoto
at both seeds but produced only 20 and 14 fingerprints at similarity $\geq 0.9$ across
the two fits, compared with 73 and 84 for MIST. MIST predicted 17 exact fingerprints at
each seed and flow predicted none. Below 0.4 Tanimoto, MolForge-A recovered zero targets
in every fit. At similarity $\geq 0.9$, it recovered 148 of 191 predictions across fits
(\cref{fig:fpquality,tab:fpquality}).

\paragraph{Application to an unknown sample.} To apply these accuracy estimates to a
survey, we need to know how closely its molecules resemble the training set and whether
accuracy at each distance holds across experimental conditions and molecular classes. We
can verify an unknown analyte's distance only after identifying its structure.

\paragraph{Limitations.} \Ice{} was selected for its similarity to the test set. Removing
analogs elsewhere may have a different effect. The same nearest distance can arise from
one close neighbor or many. The \auric{} screening procedure enforces structural
separation from the test fold but not from the validation fold. Given that fingerprint
prediction constitutes the principal bottleneck, we expect our findings to extend to
alternative fingerprint decoders. It remains the responsibility of researchers evaluating
such methods to ensure that reported accuracies reflect either the benchmark's intended
regime of structural generalization or the conditions of a clearly defined real-world application.

\section*{Impact Statement}

This study quantifies how close training analogs affect structure recovery from mass
spectra. Reporting the structural coverage of a benchmark can help researchers in
metabolomics, environmental analysis and forensic science judge whether its accuracy
estimates apply to compounds absent from their reference libraries.

\section*{Acknowledgments}

This work used Bridges-2 \citep{brown2021bridges} at the Pittsburgh Supercomputing
Center and DeltaAI at the National Center for Supercomputing Applications, through
allocation CHE260128 in the ACCESS program, which is supported by U.S. National Science
Foundation grants \#2138259, \#2138286, \#2138307, \#2137603, and \#2138296.

\newpage
\appendix
\onecolumn

\section{Proofs for \cref{sec:theory}}
\label[appendix]{app:theory}

\paragraph{Proof of \cref{prop:preservation}.}
Condition on the fragmentation law $\theta$, simulator parameters $\phi$, experimental
training and test observations, augmentation molecules, acquisition conditions, and
sample counts. For a corpus $C$, let $P_C$ and $Q_C$ denote the joint distributions of
its additional experimental and simulated spectra, respectively. By the assumed
conditional independence,
\[
  P_C = \bigotimes_{c,j} p_\theta(\cdot\mid c,\kappa_j),
  \qquad
  Q_C = \bigotimes_{c,j} q_\phi(\cdot\mid c,\kappa_j),
\]
where the products are over the prescribed spectrum records.

Let $f_C(s)\in[0,1]$ be the expected evaluation statistic after augmenting the training
set with spectra $s$, where the expectation is over the internal randomness of the common
training and evaluation procedures. Then
\[
  R_p(C)=\mathbb{E}_{P_C}[f_C],
  \qquad
  R_q(C)=\mathbb{E}_{Q_C}[f_C].
\]
Since $f_C$ takes values in $[0,1]$, the variational characterization of total variation,
with $\operatorname{TV}(P,Q)=\sup_A |P(A)-Q(A)|$, gives
\[
  |R_p(C)-R_q(C)|
  \leq \operatorname{TV}(P_C,Q_C)
  = \varepsilon(C).
\]
Applying the triangle inequality gives
\[
  |\Delta_q-\Delta_p|
  \leq \varepsilon(C_1)+\varepsilon(C_2).
\]
Under perfect simulation, $q_\phi=p_\theta$ implies $P_C=Q_C$ for every $C$, so
$\varepsilon(C)=0$ and hence $\Delta_q=\Delta_p$.

\paragraph{Imperfect simulators.}
By Pinsker's inequality and the additivity of KL divergence for product distributions,
\[
  \varepsilon(C)
  \leq
  \sqrt{
    \frac{1}{2}\sum_{c,j}
    D_{\mathrm{KL}}\left(
      p_\theta(\cdot\mid c,\kappa_j)
      \,\|\,q_\phi(\cdot\mid c,\kappa_j)
    \right)
  },
\]
where KL divergence is measured in nats. This bound may become vacuous for large
augmentation corpora, even when individual KL divergences are small. It may also be
vacuous for a deterministic simulator: if the experimental spectrum distribution at a
prescribed condition is non-atomic, its KL divergence from the corresponding point mass is infinite.

\paragraph{Proof of \cref{prop:info}.}
By the chain rule for mutual information,
\begin{align*}
  I(M^\ast; G \mid S^\ast)
  &\leq I(M^\ast; G, \theta \mid S^\ast) \\
  &= I(M^\ast; \theta \mid S^\ast)
  + I(M^\ast; \phi \mid S^\ast, \theta) \\
  &\quad + I(M^\ast; \corpus \mid S^\ast, \theta, \phi)
  + I(M^\ast; \tilde S_{\corpus} \mid S^\ast, \theta, \phi, \corpus).
\end{align*}
By assumption, the simulated spectra are a function of $(\corpus, \phi)$ and of noise
independent of $(M^\ast,S^\ast,\theta,\corpus,\phi)$; the acquisition conditions and
sample counts are fixed or determined by $(\corpus,\phi)$. Thus $\tilde S_{\corpus}$ is
conditionally independent of $(M^\ast, S^\ast, \theta)$ given $(\corpus, \phi)$, and the
last term is zero.

\paragraph{Fano's inequality.} Let $M^\ast$ be uniform on a set of $N\geq 2$ candidate
molecules and let $\hat M$ be any function of $(S^\ast, G)$ and independent randomness.
Writing $P_e=\Pr[\hat M\neq M^\ast]$, Fano's inequality and the data processing inequality give
\[
  H(M^\ast\mid S^\ast,G)
  \leq H(M^\ast\mid\hat M)
  \leq \log 2 + P_e\log N.
\]
Since $H(M^\ast\mid S^\ast,G)=\log N-I(M^\ast; S^\ast)-I(M^\ast; G\mid S^\ast)$, we obtain
\begin{equation*}
  \Pr[\hat M \neq M^\ast] \;\geq\; 1 - \frac{I(M^\ast; S^\ast) + I(M^\ast; G \mid S^\ast)
  + \log 2}{\log N}.
\end{equation*}
This illustration assumes a uniform prior over candidates. In the formula track, the
molecular formula may be included among the observations. Alternatively, when
conditioning throughout on a fixed formula $F=f$, the same argument applies with the
candidate count $N_f\geq 2$ for that formula and with all information quantities
conditioned on $F=f$; for a nonuniform conditional prior, the initial entropy $\log N_f$
in the derivation is replaced by $H(M^\ast\mid F=f)$.

\section{Lower Bounds and Screening}
\label[appendix]{app:mces}

\paragraph{The degree bound.} For a vertex $v$ let $\delta(v)$ be its weighted degree,
the sum of the weights of its edges. For an element $a$ let $\delta_a(G)$ be the vector
of the weighted degrees of the vertices of $G$ with element $a$, sorted in decreasing
order and padded with zeros to the length of the longer of $\delta_a(G)$ and
$\delta_a(G')$. Then $B_3 = \tfrac12 \sum_a \lVert \delta_a(G) - \delta_a(G') \rVert_1$.

\paragraph{Cost model.} Let $G = (V, E)$ and $G' = (V', E')$ be molecular graphs with
element labels on vertices and weights $w(\cdot) \in \{1, 1.5, 2, 3\}$ on edges. A
feasible solution of the integer program of \citet{kretschmer_mces_2025} is an injective
map $\phi$ from a subset of $V$ to $V'$ that preserves element labels. An edge $uv \in E$
is matched to the edge $\phi(u)\phi(v)$ if both endpoints are mapped and the latter is an
edge of $G'$; all other edges of the two graphs are unmatched. The cost of $\phi$ is the
sum of $w(e)$ over unmatched edges and of $|w(e) - w(e')|$ over matched pairs $(e, e')$,
and $d(G, G')$ is the minimum cost. Two properties of a feasible solution are used below.
Every edge belongs to at most one matched pair, because $\phi$ is injective. Matched
edges have the same class, the class of an edge being the unordered pair of the elements
at its endpoints, because $\phi$ preserves labels.

\begin{proof}[Proof of \cref{prop:bounds}]
  \emph{$B_1$.} In class $\ell$ at most $\min(a_\ell, b_\ell)$ edges of each graph are
  matched. At least $a_\ell - \min(a_\ell, b_\ell)$ edges of class $\ell$ in $G$ are
  therefore unmatched, each at the cost of its weight, and their total cost is at least
  the total weight of the lightest edges of that number. The same holds for $G'$. Matched
  pairs cost at least zero, and summing over classes gives $B_1 \leq d$.

  \emph{$B_2$.} Let $t$ be the number of matched pairs in an optimal solution and $S =
  \sum_{\ell, w} \min(a_{\ell w}, b_{\ell w})$. A matched pair costs zero only if its
  edges have the same class and the same weight, so at most $S$ pairs cost zero, and
  every other pair costs at least $\tfrac12$, the smallest difference between two
  distinct weights. The $|E| + |E'| - 2t$ unmatched edges cost at least 1 each. Hence $d
  \geq |E| + |E'| - 2t + \tfrac12 \max(0, t - S)$. The right-hand side decreases in $t$,
  and $t \leq \min(|E|, |E'|)$, which gives $d \geq \bigl|\,|E| - |E'|\,\bigr| + \tfrac12
  \bigl(\min(|E|, |E'|) - S\bigr) = B_2$; the last term is non-negative because $S \leq
  \min(|E|, |E'|)$.

  \emph{$B_3$.} This is the first bound of \citet{kretschmer_mces_2025}; we include the
  argument for completeness. Fix a feasible $\phi$. For $v \in V$ let $c(v)$ be the sum,
  over the edges $e$ at $v$, of $w(e)$ if $e$ is unmatched and of $|w(e) - w(e')|$ if $e$
  is matched to $e'$. For $v' \in V'$ let $u(v')$ be the total weight of the unmatched
  edges at $v'$. Every unmatched edge is counted at its two endpoints and every matched
  pair at the two endpoints of its edge in $G$, so $\sum_{v} c(v) + \sum_{v'} u(v') =
  2\,\mathrm{cost}(\phi)$. If $v$ is mapped to $v' = \phi(v)$, the matched edges at $v$
  correspond one to one to the matched edges at $v'$, so $\delta(v) - \delta(v')$ equals
  the weight of the unmatched edges at $v$, minus that of the unmatched edges at $v'$,
  plus the sum of $w(e) - w(e')$ over the matched pairs at $v$; hence $|\delta(v) -
  \delta(v')| \leq c(v) + u(v')$. If $v$ is not mapped, all its edges are unmatched and
  $c(v) = \delta(v)$; if $v'$ is not an image, $u(v') = \delta(v')$. Summing over all
  vertices bounds $2\,\mathrm{cost}(\phi)$ from below by the $\ell_1$ cost of a pairing,
  within each element, of the weighted degrees of $G$ with those of $G'$ in which
  unpaired values are paired with zero. Among such pairings the cost is smallest when
  both lists are sorted and paired by rank, which is $2 B_3$.
\end{proof}

\paragraph{Evaluating the bounds in batches.} \citet{oga_critical_2026} use similar
bounds to compare all pairs within a molecular library. Here we compare each candidate
with the same 2,997 test graphs. We therefore tabulate bond orders and weighted degrees
once for the test fold and reuse them for each batch of candidates.

For $B_1$, consider a candidate with three carbon--oxygen bonds of orders $(2,1,1)$ and a
test graph with only two carbon--oxygen bonds. At least one bond must remain unmatched.
To obtain a lower bound on its cost, we allow the two heaviest bonds to match. Encoding
the test graph's count as $(1,1,0)$ gives a matched weight of at most
$(2,1,1)\cdot(1,1,0)=3$, leaving at least $4-3=1$ edit. In general, position $j$ of the
binary vector indicates whether the graph has at least $j$ bonds of that class. Two
matrix products apply this calculation in both directions across all classes and graph
pairs in a batch.

For $B_2$, we distinguish single and double carbon--oxygen bonds, and likewise separate
every other class by bond order. The dot product of two binary count vectors gives the
smaller count. Summing these products over classes and orders gives $S$, the maximum
number of zero-cost matches allowed by the bond counts. A third matrix product computes
$S$ for all pairs. For $B_3$, we compare the sorted weighted degrees of atoms of the same
element, sum the absolute differences and divide by two because each bond has two endpoints.

We allocate as many positions for each bond class or element as the largest count in the
test fold. Candidate bonds beyond this limit have no possible partner, so their full
weight contributes to $B_1$ and they cannot increase $S$. Truncating the degree vectors
at the same element-specific limit can only weaken $B_3$, since each omitted difference
is nonnegative.

\paragraph{Screening for test analogs.} Since MCES ignores stereochemistry, we screen
each graph once. We rule out pairs with $\max(B_1,B_2,B_3)\geq 10$ and examine the rest
in increasing order of this bound. The myopic MCES implementation (version 1.3.2,
\citealp{kretschmer_mces_2025}) pairs atoms of the same element to minimize differences
in neighboring elements and bond orders. This gives a lower bound because the local
matches need not agree on a single atom map. If this bound is inconclusive, we use the
CBC integer programming solver to find a consistent map.

One feasible map costing less than ten edits suffices to exclude the candidate, and we
stop at the first such match. To retain a candidate, we must establish $d\geq 10$ for
\emph{every} test graph. We can rule out an analog if a lower bound reaches ten, if the
solver proves that ten is optimal, or if it proves that no map costs ten edits or less.

We allow 60 seconds per pair and retry unresolved pairs with limits of 900 and then 7,200
seconds. If a run times out, a feasible map costing less than ten still establishes an analog.

\paragraph{Nearest-distance intervals.} For the exposure analysis we reverse the search.
For each test graph $m$, we seek its closest neighbor in $\corpus$, the union of the
experimental training fold and the augmentation set under study. We first examine
molecules with high Morgan fingerprint Tanimoto similarity to find a low-cost map. We
then consider the entire training set, regardless of fingerprint similarity. If the best
map found so far costs $U$, any molecule with a lower bound of at least $U$ can be
skipped. For each remaining candidate we use SCIP (120 seconds per pair) to search for a
map costing at most $U-0.5$, since costs change in half-edit increments. Each better map
lowers $U$ and can rule out further candidates.

Let $L_c$ be the strongest lower bound established for the pair $(m,c)$, including any
guarantee from the benchmark split or the analog screen. At the end of the search,
\[
  \underline{e}=\min_{c\in\corpus} L_c \;\leq\; e_{\corpus}(m) \;\leq\; U=\overline{e}.
\]
The distance is exact when the endpoints coincide. Of the 86 wider intervals for \Ice{},
50 lie below ten and 10 lie entirely at or above ten. Only 26 leave analog status
unresolved (\cref{tab:intervals}).

\begin{table}[h]
  \caption{Nearest training distances and analog status for 2,997 test graphs. Each graph
    contributes once to each group of columns. The status is unresolved when
    $\underline{e}<10\leq\overline{e}$. The random subset is the one used for the
  structural audit (\cref{tab:corpora}).}
  \label{tab:intervals}
  \centering\small
  \begin{tabular}{@{}lrrrrr@{}}
    \toprule
    & \multicolumn{2}{c}{Nearest distance} & \multicolumn{3}{c}{Analog status} \\
    \cmidrule(lr){2-3}\cmidrule(l){4-6}
    Training set & Exact & Interval only & Present ($\overline{e}<10$) & Absent
    ($\underline{e}\geq 10$) & Unresolved \\
    \midrule
    Train fold & 1,389 & 1,608 & 0 & 2,997 & 0 \\
    \Ice{} (original) & 2,911 & 86 & 2,957 & 14 & 26 \\
    \IceR{} (random) & 2,896 & 101 & 2,951 & 20 & 26 \\
    \IceAF{} (analog-free) & 2,314 & 683 & 0 & 2,997 & 0 \\
    \bottomrule
  \end{tabular}
\end{table}

\paragraph{Median distances for the larger corpora.} We reused feasible maps after
checking that the corresponding molecules belonged to the training set. For \auric{}, the
screen and the experimental split give a lower bound of ten for every test graph. We
found maps costing exactly ten for 2,349 of the 2,997 graphs, which fixes the median at ten.

For \Gla{}, we also used RASCAL \citep{raymond_rascal_2002} in RDKit to align each test
graph with up to 16 nearest neighbors by ECFP4 similarity. We verified that each map was
injective and preserved elements, recomputed its cost and retained only molecules within
MIST's formula range. For 1,680 test graphs we found a map costing at most five edits.
This bounds the median from above because other molecules may be closer.

\FloatBarrier
\section{\auric{}}
\label[appendix]{app:auric}

\paragraph{Sources and deduplication.} We merged MOSES, COCONUT, DSSTox, HMDB and the
MassSpecGym 4-million and 2.5-million collections using RDKit 2026.03.3. We deduplicated
their union by canonical isomeric SMILES, preserving distinct stereoisomers. The timing
in \cref{sec:mces} covers the 6,501,694 graphs screened from these sources. We then added
one representative per new connectivity from ChEMBL, MINE and ChEBI, followed by the 23
collections of \citet{xie_csu-ms2_2025}. We identified matching connectivities by
agreement of either the first InChIKey block or the canonical SMILES after removing stereochemistry.

\paragraph{Eligibility.} We applied the same criteria regardless of source. We excluded
connectivity matches to any experimental MassSpecGym fold and exact fingerprint matches
to test molecules under either the 4,096-bit ECFP4 or the RDKit path fingerprint. To
reflect the [M+H]$^+$ and [M+Na]$^+$ adducts in MassSpecGym, we required a single neutral
molecule. We excluded radicals, isotope labels and elements absent from the benchmark. We
also used heuristic rules to exclude potentially labile groups such as acyl halides,
acyclic peroxides and unstabilized enols. These rules can exclude observable compounds.
The plausibility checks flagged 48 of the 31,602 molecules (0.15\%) with experimental
spectra in MassSpecGym.

\paragraph{Structural separation.} We screened each eligible graph against all 2,997
MassSpecGym test graphs (\cref{app:mces}). Only entries at least ten edits from every
test graph entered the training set. We released the excluded analogs separately, without
simulated spectra.

\begin{table}[h]
  \caption{\auric{} screening outcomes across all sources. Stereoisomers count as
  separate entries but share the same MCES distance.}
  \label{tab:auricscreen}
  \centering\small
  \begin{tabular}{@{}llrr@{}}
    \toprule
    Selection & MCES distance to nearest test graph & Entries & Share \\
    \midrule
    Training entries & $\geq 10$ & 16,794,327 & 96.9\% \\
    Held-out analogs & $< 10$ & 536,670 & 3.1\% \\
    \midrule
    Total & & 17,330,997 & 100.0\% \\
    \bottomrule
  \end{tabular}
\end{table}

\paragraph{Spectrum simulation.} Both GLACIER and FraGNNet were fitted exclusively on the
MassSpecGym training fold. To sample collision energies representative of that fold, we
divided its [M+H]$^+$ spectra into eight equal-sized groups by normalized collision
energy, defined as $500$ times the collision energy in eV divided by the precursor $m/z$.
We simulated protonated molecules at the eight group centers (14, 25, 34, 45, 61, 77, 99
and 165) with both models.

Each simulator produced eight spectra per supported input structure. Several entries can
share a prediction, particularly for FraGNNet, which ignores stereochemistry. GLACIER
produced 133,309,032 spectra from 16,663,629 structures and FraGNNet produced 121,202,184
spectra from 15,150,273 graphs (\cref{tab:streamcoverage}). The combined training corpus
contains 254,511,216 spectra.

\FloatBarrier
\section{Models and Training}
\label[appendix]{app:models}

\paragraph{MIST.} We use the MIST architecture released with FRIGID
\citep{goldman_annotating_2023,bohde_frigid_v3_2026}. A two-layer transformer with eight
attention heads and a hidden dimension of 640 encodes the precursor formula and the
annotated peaks. Four refinement layers predict progressively longer fingerprints, ending
with the 4,096-bit radius-two Morgan fingerprint. The loss is the final cosine distance
plus $0.4$ times the sum of the intermediate cosine distances.

We train on up to ten of the most intense annotated peaks and use all annotated peaks at
inference. Our implementation masks padding before the attention softmax. This prevents
the error reported by \citet{liu_massspecgym_2026}, which allowed the lengths of other
spectra in a batch to affect a prediction.

\paragraph{Discrete flow.} The flow uses MIST's spectrum encoder architecture. A
four-layer transformer with six heads and a hidden dimension of 384 represents the
fingerprint as 64 tokens of 64 bits. Each update combines self-attention across tokens
with cross-attention to the encoded peaks. We minimize binary cross-entropy against the
clean fingerprint along the mixture path in \cref{sec:experiments}. At inference, we draw
64 fingerprints per spectrum, each in 64 steps on a quadratic time grid with shorter
steps near the end.

\paragraph{Fingerprint decision rule.} For \auric{}, we estimate the probability $p_i$
that bit $i$ is active. For MIST we use its score clipped to $[0,1]$. For the flow we use
$p_i=(n_i+\pi_i)/65$, where $n_i$ counts the samples with bit $i$ active and $\pi_i$ is
its frequency in the training mixture.

For a prediction $A$ of size $k>0$, the intersection with the target $Y$ depends on bits
inside $A$ and the union size on bits outside it. Assuming independent target bits and
using $1/r=\int_0^1 t^{r-1}\,dt$, we obtain
\begin{equation*}
  \mathbb{E}\biggl[\frac{|A \cap Y|}{|A \cup Y|}\biggr] = \Bigl(\sum_{i \in A} p_i\Bigr)
  \int_0^1 t^{k-1} \prod_{j \notin A} (1 - p_j + p_j t)\, dt.
\end{equation*}
For fixed $k$, both factors favor the $k$ most probable bits. We use quadrature to
compare these sets and select the one with the highest expected Tanimoto. We also
consider the empty set, with score $\Pr(Y=\varnothing)$. For ICEBERG, we use MIST's
original threshold of 0.187.

\paragraph{Training and checkpoint selection.} Both encoders used Adam with a peak
learning rate of $7.7\times10^{-4}$, 10\% warm-up and cosine decay. On full \auric{},
they saw the same 363,973,050 examples in the same order within each seed. MIST made
1,421,850 updates with batches of 256 and the flow made 44,550 with batches of 8,192.

For \auric{}, we sampled without replacement within each pass and used the final
exponential moving average of the weights. For ICEBERG, we sampled with replacement and
selected the checkpoint with the lowest validation loss.

\paragraph{Structure decoding.} MolForge translates sorted bit indices into SMILES using
six encoder and six decoder layers with eight heads and a hidden dimension of 512. We
rank the ten candidates by log probability and discard invalid structures and duplicate
connectivities without refilling the beam.

We trained each decoder from scratch on 36,679,530 examples in batches of 1,024. For
MolForge-T, we screened the MassSpecGym 2.5-million collection against the validation and
test folds. We excluded connectivity matches and ECFP4 neighbors (Tanimoto $\geq 0.7$).
After reserving a decoder validation set, 2,445,302 molecules remained. For MolForge-A,
we applied the 512-token limit to \auric{} and retained 16,068,616 distinct connectivities.

\paragraph{Hardware and GPU time.} On full \auric{}, MIST training took 8.17--8.25
GPU-hours per run on one GH200. The flow took 1.44--1.50 hours on four GH200s (5.77--6.01
GPU-hours). Training MolForge-T took 7.09 GPU-hours on four A100s and MolForge-A took
5.34 GPU-hours on four GH200s.

\FloatBarrier

\section{Additional Results}
\label[appendix]{app:results}

\begin{table}[h]
  \caption{MCES distance and ECFP4 Tanimoto similarity (2,048 bits). The left panel
    counts training molecules reaching 0.7 similarity to any test molecule. The right pairs
    each test molecule with its closest known MCES neighbor and reports median similarity
    (10th--90th percentiles). A pair below 0.7 survives only if the neighbor also falls
  below 0.7 for every other test molecule.}
  \label{tab:calibration}
  \centering\small
  \begin{tabular}{@{}lrr@{\hskip 2.5em}lrcrr@{}}
    \toprule
    \Ice{} (original) & $n$ & Tan.\ $\geq 0.7$ & MCES & Test mol. & Pairwise Tanimoto &
    $< 0.7$ & Retained \\
    \midrule
    MCES $< 10$ to a test molecule & 73,601 & 35,364 & 0 & 24 & 0.81 (0.66--0.90) & 20.8\% & 5 \\
    MCES $\geq 10$ to all test molecules & 353,302 & 7,902 & 1 & 1,887 & 0.83
    (0.71--0.90) & 7.6\% & 132 \\
    Removed by an earlier rule & 8,176 & 2,041 & 1.5--2 & 529 & 0.78 (0.64--0.88) & 25.5\% & 119 \\
    & & & 2.5--4 & 321 & 0.72 (0.57--0.90) & 43.3\% & 127 \\
    & & & 4.5--9.5 & 196 & 0.64 (0.47--0.77) & 74.0\% & 135 \\
    & & & $\geq 10$ & 40 & 0.53 (0.27--0.78) & 75.0\% & 26 \\
    \bottomrule
  \end{tabular}
\end{table}

\paragraph{Formula-only control.}
\label[appendix]{app:controls}
We tested bit-frequency thresholds of 0.2, 0.3, 0.4 and 0.5 using 4,096-bit radius-two
Morgan fingerprints without stereochemistry. The highest mean validation Tanimoto
occurred at 0.3 for both corpora. In \cref{tab:formulacontrol}, \emph{Random} and
\emph{Best} give the mean and maximum similarity to the target within each lookup group.

\FloatBarrier
\section{Paired Estimates and Fingerprint Quality}
\label[appendix]{app:paired}

\paragraph{Equal weighting by molecule.} We first averaged over the spectra of each test
molecule. On full \auric{}, mean fingerprint Tanimoto was 0.0037 higher for the flow than
for MIST. For MIST, using the full FraGNNet collection instead of the sample improved
Tanimoto by 0.0228. The small top-10 differences changed sign with the weighting. The
flow led by 0.10 percentage points with MolForge-A and 0.09 with MolForge-T when weighted
by molecule. MIST led when weighted by spectrum (\cref{sec:floor}).

\paragraph{Decoder coverage.} MolForge-A returned no valid candidate for 362 and 369
spectra in the two MIST runs, 279 in each flow run and six with true fingerprints. We
counted these cases as misses.

\begin{table}[!ht]
  \centering\small
  \caption{ICEBERG results grouped by the upper bound on nearest distance before removal.
    Differences are random minus targeted removal, averaged over three paired seeds with
    equal weight per spectrum. Parentheses give 95\% molecule-level bootstrap intervals. Of
  the 40 molecules in the last row, 14 have no analog and 26 have unresolved status.}
  \label{tab:strata}
  \begin{tabular}{@{}lrrrr@{}}
    \toprule
    Original MCES & Graphs & Spectra & Top-10 difference (points) & FP Tanimoto difference \\
    \midrule
    0 & 24 & 442 & 42.99 (8.09, 71.34) & 0.403 (0.308, 0.481) \\
    1 & 1,887 & 12,329 & 13.49 (11.35, 15.73) & 0.227 (0.212, 0.244) \\
    1.5--2 & 529 & 2,370 & 4.11 (2.99, 5.40) & 0.116 (0.101, 0.132) \\
    2.5--4 & 321 & 1,556 & 2.63 (1.68, 3.81) & 0.077 (0.059, 0.096) \\
    4.5--9.5 & 196 & 670 & 1.49 (0.51, 2.73) & 0.041 (0.026, 0.056) \\
    $\geq 10$ & 40 & 189 & $-$0.18 ($-$0.69, 0.00) & 0.027 ($-$0.022, 0.085) \\
    \bottomrule
  \end{tabular}
  \par\smallskip
  \begin{minipage}{.96\textwidth}\small
    Molecules with a neighbor within two edits before removal accounted for 96.6--97.6\%
    of top-10 hits after random removal and 90.7--95.9\% after targeted removal across
    the three seeds.
  \end{minipage}
\end{table}

\begin{table}[!ht]
  \centering\small
  \caption{Results by seed on full \auric{}. Each row covers 17,556 test spectra. We
    count exact fingerprint matches and spectra for which the decoder recovered the correct
  connectivity at rank one or within the first ten candidates.}
  \label{tab:fullseeds}
  \begin{tabular}{@{}lrrrrrrr@{}}
    \toprule
    & & & & \multicolumn{2}{c}{MolForge-T} & \multicolumn{2}{c}{MolForge-A} \\
    \cmidrule(lr){5-6}\cmidrule(l){7-8}
    Encoder & Seed & FP Tanimoto & Exact fingerprints & Top 1 & Top 10 & Top 1 & Top 10 \\
    \midrule
    MIST & 1 & 0.3381 & 17 & 60 & 89 & 70 & 105 \\
    MIST & 2 & 0.3395 & 17 & 95 & 120 & 87 & 130 \\
    Discrete flow & 1 & 0.3472 & 0 & 31 & 96 & 46 & 106 \\
    Discrete flow & 2 & 0.3405 & 0 & 20 & 50 & 40 & 78 \\
    \bottomrule
  \end{tabular}
\end{table}

\begin{figure}[!ht]
  \centering
  \includegraphics[width=.87\textwidth]{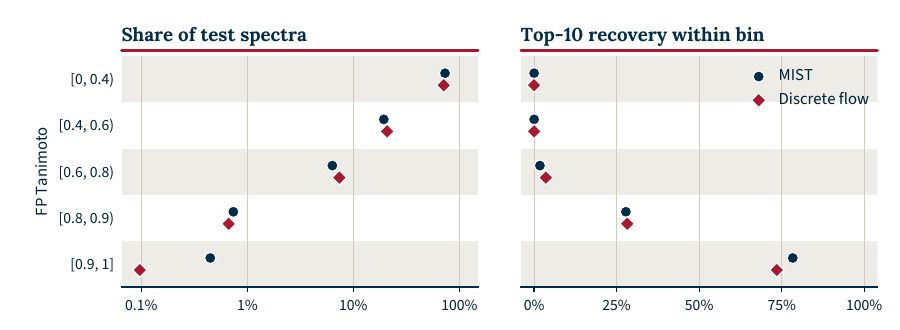}
  \caption{Fingerprint quality on full \auric{}, pooling both seeds for each encoder. The
    left panel shows the share of predictions in each Tanimoto interval on a logarithmic
  scale. The right panel shows MolForge-A top-10 recovery within each interval.}
  \label{fig:fpquality}
\end{figure}

\begin{table}[!ht]
  \centering\small
  \caption{MolForge-A top-10 matches out of all test spectra in each Tanimoto interval.
  The interval for a given spectrum can change with the encoder and seed.}
  \label{tab:fpquality}
  \begin{tabular}{@{}lrrrrrr@{}}
    \toprule
    Encoder & Seed & $[0,0.4)$ & $[0.4,0.6)$ & $[0.6,0.8)$ & $[0.8,0.9)$ & $[0.9,1]$ \\
    \midrule
    MIST & 1 & 0 / 12,832 & 1 / 3,425 & 18 / 1,088 & 32 / 138 & 54 / 73 \\
    MIST & 2 & 0 / 12,846 & 0 / 3,370 & 21 / 1,135 & 40 / 121 & 69 / 84 \\
    Discrete flow & 1 & 0 / 12,341 & 0 / 3,663 & 53 / 1,394 & 40 / 138 & 13 / 20 \\
    Discrete flow & 2 & 0 / 12,619 & 1 / 3,632 & 39 / 1,195 & 26 / 96 & 12 / 14 \\
    \bottomrule
  \end{tabular}
\end{table}

\end{document}